\documentclass[10pt,twocolumn,letterpaper]{article}

\usepackage[pagenumbers]{cvpr} 

\definecolor{cvprblue}{rgb}{0.21,0.49,0.74}
\usepackage[pagebackref,breaklinks,colorlinks,allcolors=cvprblue]{hyperref}

\def\confName{CVPR}
\def\confYear{2027}

\usepackage{graphicx}
\usepackage{booktabs,tabularx,array}
\usepackage{xcolor,colortbl}
\usepackage{microtype}
\usepackage{comment}
\usepackage{amsthm}
\newtheorem{lemma}{Lemma}
\newtheorem{proposition}{Proposition}
\newtheorem{corollary}{Corollary}

\AtBeginEnvironment{equation}{%
  \setlength{\abovedisplayskip}{5pt plus 1pt minus 1pt}%
  \setlength{\belowdisplayskip}{5pt plus 1pt minus 1pt}%
  \setlength{\abovedisplayshortskip}{5pt plus 1pt minus 1pt}%
  \setlength{\belowdisplayshortskip}{5pt plus 1pt minus 1pt}%
}

\newif\ifmainstd
\mainstdtrue

\newcommand{\maincell}[2]{%
  #1%
  \ifmainstd
    \,{\scriptsize$\pm$\,#2}%
  \fi
}

\usepackage[most]{tcolorbox}

\definecolor{promptblue}{HTML}{70BED8}
\definecolor{promptgray}{HTML}{F2F2F2}

\newtcolorbox{cotpromptbox}{%
    enhanced,
    width=\linewidth,
    title={Prompt Templates:},
    colback=promptgray,
    colframe=promptblue,
    colbacktitle=promptblue,
    coltitle=white,
    fonttitle=\bfseries\fontsize{12}{14}\selectfont,
    fontupper=\fontsize{10}{11.2}\selectfont,
    boxrule=0.4pt,
    titlerule=0pt,
    arc=3mm,
    outer arc=3mm,
    boxsep=0pt,
    left=7mm,
    right=7mm,
    top=3mm,
    bottom=4mm,
    lefttitle=7mm,
    righttitle=7mm,
    toptitle=1mm,
    bottomtitle=1mm,
    before skip=0pt,
    after skip=0pt,
    before upper={%
        \setlength{\parindent}{0pt}%
        \setlength{\parskip}{0pt}%
    }
}

\newcommand{\promptboxed}{%
    \texttt{\textbackslash\textbackslash boxed\{\{\}\}}%
}

\newcommand{\promptgap}{\par\vspace{8pt}}

\title{Resource-Constrained Sampling for Long-Tailed Multi-Domain RLVR}

\author{%
\setcounter{footnote}{1}%
An Li$^{1,2}$ \quad
Xuan-Zheng Lin$^{1,2}$ \quad
Min-Ling Zhang$^{1,2}$ \quad
Tong Wei$^{1,2}$\thanks{Corresponding author.}\\[0.6em]
\textsuperscript{1}School of Computer Science and Engineering,
Southeast University, Nanjing 210096, China\\
\textsuperscript{2}Key Laboratory of Computer Network and
Information Integration (Southeast University)\\[0.3em]
}

\usepackage{fancyhdr}

\begin{document}
\maketitle
\begin{abstract}
This paper studies training resource allocation in long-tailed multi-domain reinforcement learning with verifiable rewards (RLVR) for vision-language tasks. To guide allocation between data-rich head domains and data-scarce tail domains, we characterize each domain’s response to prompt diversity and continued optimization through controlled single-domain experiments. Some domains achieve most of their gains with few distinct prompts and limited optimization, while others benefit from greater diversity and continued training. Sampling domains in proportion to their size or with equal probability overlooks these differences in learning potential. We introduce Reinforcement Learning with Resource-constrained Sampling (RLRS), a simple but effective approach that allocates training resources according to online estimates of domain learning potential. Within each selected domain, RLRS estimates prompt utility from mean absolute rollout advantages and samples higher-utility prompts more frequently. Because prompt reuse varies across domains, these estimates are based on different numbers of rollout observations. As utility estimates within a domain become more reliable on average, RLRS strengthens prompt prioritization. Experiments on visual question-answering tasks under long-tailed multi-domain training show consistent gains in overall accuracy over strong curriculum baselines.
\end{abstract}    
\section{Introduction}
\label{sec:intro}
Reinforcement learning with verifiable rewards (RLVR) has emerged as an effective post-training approach for improving the reasoning capabilities of multimodal large language models (MLLMs)~\cite{liu2025visual,zhang2025r1,tan2026reason,wang2026sota}.
To broaden these capabilities, RLVR is increasingly applied to data from multiple vision-language domains~\cite{sarch2026vero,liang2025modomodo,zhang2026openmmreasoner,yang2025r1}.
In practice, however, multi-domain datasets often exhibit a long-tailed distribution, with substantially more prompts in head domains than in tail domains~\cite{song2025head,cheng2026revisiting,parashar2024neglected}.
Yet larger domains do not necessarily offer greater gains from further training, and individual prompts provide learning signals that differ in strength and evolve with the policy~\cite{bae2026online,zheng2026act,sun2026improving}.
This raises a central question: \textit{Under a fixed training budget, how should resources be allocated across domains and among prompts within each domain to maximize overall performance?}

Answering this question requires understanding how domains respond to additional training compute and greater prompt diversity.
We first conduct single-domain RLVR experiments to examine how performance changes with the number of optimization steps and unique training prompts.
The results reveal pronounced differences across domains (see~\cref{fig:single-domain}): some reach a performance plateau early in training and are relatively insensitive to prompt diversity, whereas others continue to improve with longer training and benefit substantially from additional unique prompts.

These observations motivate adapting both compute allocation across domains and prompt selection within each domain.
Static sampling weights cannot respond to changes in how much each domain benefits from further training.
Within domains, prioritizing prompts that provide stronger learning signals to the current policy can help make better use of limited prompt pools, particularly in data-scarce tail domains.
However, the evidence available for estimating prompt utility can vary substantially across domains: prompts in tail domains may be revisited frequently, while many prompts in head domains receive few rollout observations.
An effective sampler must therefore track prompt utility as the policy evolves and adjust the strength of prioritization according to how reliably utility can be estimated within each domain.

Several curriculum learning methods formulate domain selection in multi-domain RLVR as a multi-armed bandit problem, adapting domain sampling probabilities based on rollout feedback~\cite{chen2025self,wang2025dump,yu2026pac,yang2026transferability}.
These methods adjust compute allocation across domains but typically rely on uniform prompt sampling or predefined difficulty queues within each domain.
At the prompt level, post-rollout filtering methods such as dynamic sampling in DAPO~\cite{yu2026dapo} discard rollout groups whose responses are all correct or all incorrect, then resample to fill the batch.
Pre-rollout methods, including DOTS~\cite{sun2026improving}, GRESO~\cite{zheng2026act}, and Prompt Replay~\cite{baroian2026prompt}, prioritize prompts before generation using predicted difficulty or historical reward dynamics.
These approaches nevertheless face limitations in resource-constrained long-tailed multi-domain settings.
Post-rollout filtering can require additional generation to replenish discarded groups.
Meanwhile, these pre-rollout selectors do not jointly account for domain-specific learning dynamics and differences in how reliably prompt utility can be estimated.

\begin{figure}[t]
  \centering
  \includegraphics[width=1.05\linewidth]{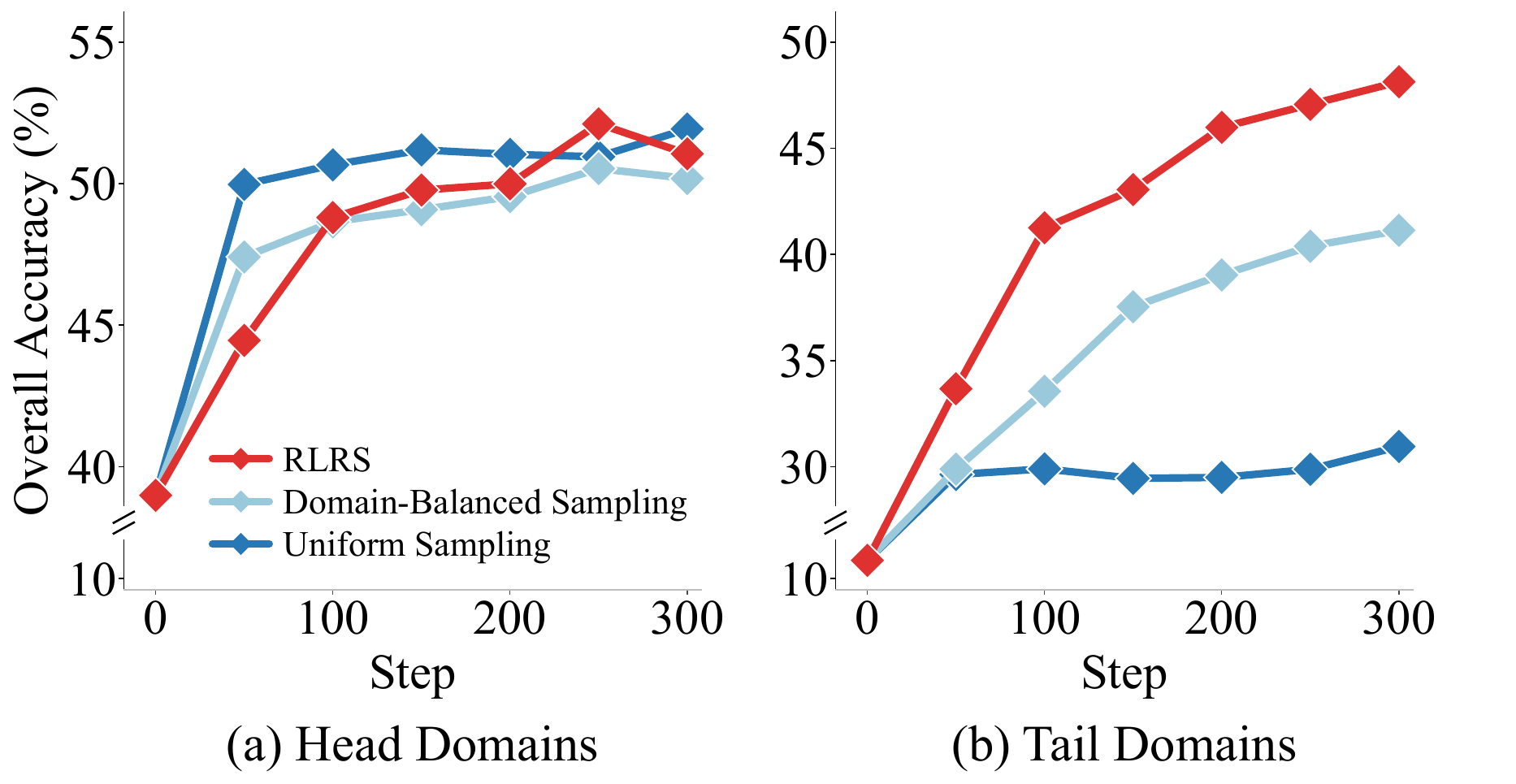}
  \caption{
\textbf{Accuracy on head and tail domains during training.}
On the constructed \textit{Longtail-1} dataset, where domains with larger observed gains from additional training lie in the tail, RLRS achieves substantially higher accuracy on tail domains than uniform and domain-balanced sampling, while maintaining comparable accuracy on head domains.
}
  \label{fig:comparison}
\end{figure}

To address these challenges, we propose Reinforcement Learning with Resource-constrained Sampling (RLRS), an adaptive sampling method that coordinates online domain reweighting with reliability-guided prompt resampling.
At each training step, an online curriculum controller adjusts domain sampling probabilities using rollout feedback.
Within each selected domain, RLRS estimates prompt utility and tracks the reliability of these estimates.
It places greater weight on utility-based prioritization as domain-level reliability increases, while retaining a uniform sampling component for exploration.
We evaluate RLRS on two long-tailed dataset variants constructed from the same curated multimodal reasoning benchmark.
One places domains with larger observed gains from additional training in the tail  (see \cref{fig:comparison}); the other places domains with smaller gains in the tail.
RLRS consistently outperforms strong curriculum baselines in overall accuracy across both configurations.
In summary, our contributions are:
\begin{itemize}
    \item We show that multimodal reasoning domains respond differently to additional training compute and greater prompt diversity. These findings motivate allocating compute according to how much each domain benefits from further training and prioritizing prompts that provide stronger learning signals when prompt availability is limited.
    \item We propose RLRS, an adaptive sampling method that coordinates online domain reweighting with reliability-guided prompt resampling. Using Bayesian estimates of prompt utility, RLRS places greater weight on utility-based prioritization as domain-level reliability increases, while retaining uniform sampling for exploration.
    \item We evaluate RLRS across five multimodal reasoning domains under two complementary long-tailed configurations. With a fixed training budget, RLRS achieves better performance than static sampling and online curriculum learning baselines across both configurations.
\end{itemize}

\section{Methodology}
\label{sec:method}

\begin{figure*}[t]
  \centering
  \includegraphics[width=1.0\linewidth]{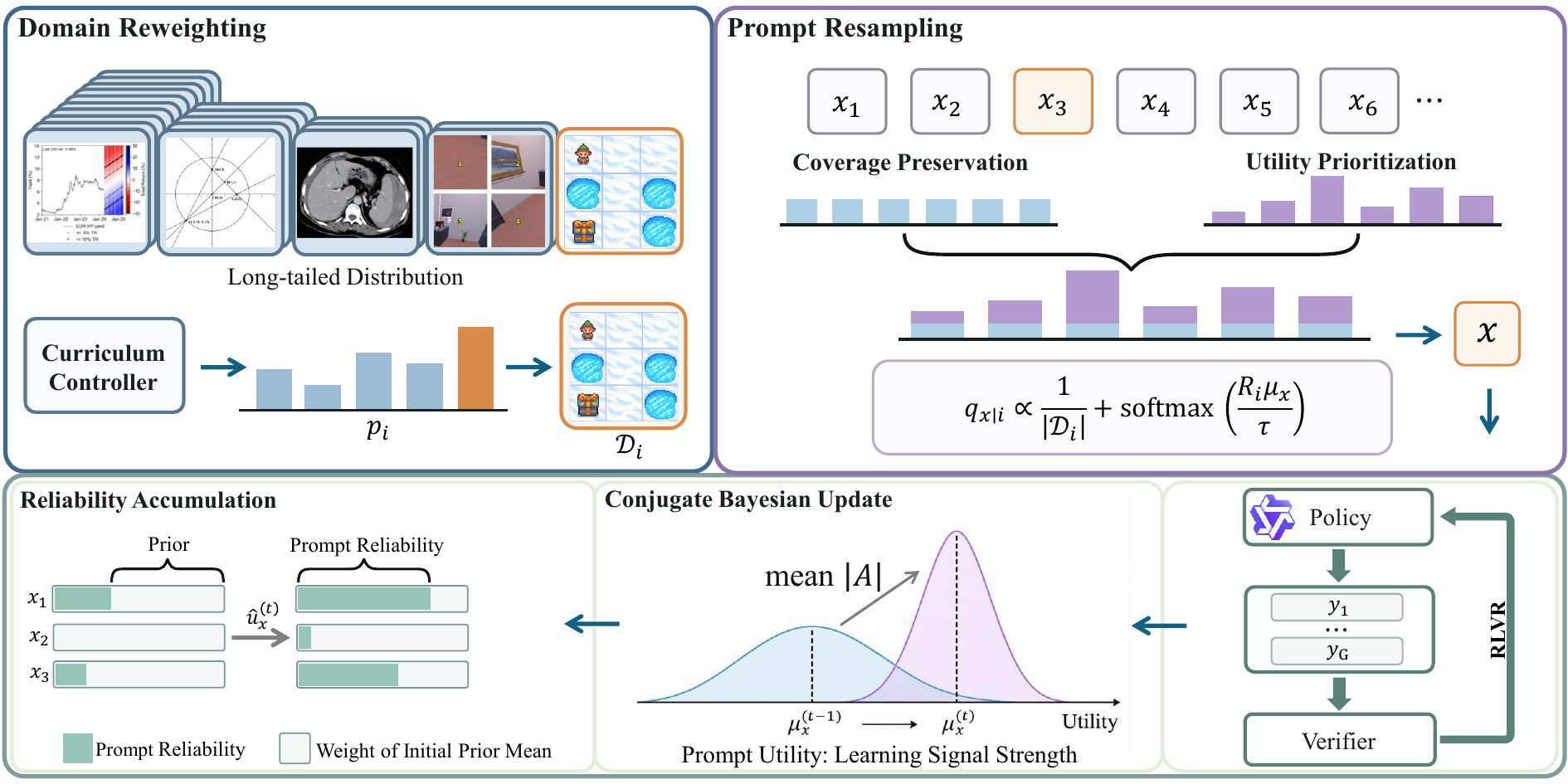}
  \caption{
  \textbf{Overview of the proposed RLRS approach.}
At each training step, an online curriculum controller adjusts domain sampling weights.
Within each selected domain, prompt resampling balances coverage with utility-based prioritization.
Using mean absolute rollout advantages as a proxy for learning signal strength, RLRS refines Gaussian beliefs about prompt utility through conjugate Bayesian updates.
Prompt reliability measures the total weight assigned to observed utility values in the posterior mean.
Averaging this reliability across prompts within a domain yields a domain-level measure that controls the strength of prioritization.
    }
  \label{fig:overview}
\end{figure*}

\textbf{Preliminaries.} 
We study the allocation of training resources in long-tailed multi-domain RLVR. Let $\{\mathcal{D}_i\}_{i=1}^{K}$ denote the datasets for $K$ distinct domains, with $\mathcal{D}=\bigcup_{i=1}^{K}\mathcal{D}_i$. In the long-tailed setting, domain sizes $|\mathcal{D}_i|$ differ substantially between head and tail domains. 
At training step $t$, let $P^{(t)}$ denote the prompt sampling distribution over $\mathcal{D}$, with $P_x^{(t)}$ the probability assigned to prompt $x$.
For each sampled prompt $x\sim P^{(t)}$, the rollout policy $\pi_{\theta_{\mathrm{old}}}$ generates $G$ responses, each receiving a verifier-assigned reward $r_j$.
We compute the group-normalized advantage as
\begin{equation}
\widehat{A}_j = \frac{r_j - \operatorname{mean}\left(\{r_k\}_{k=1}^{G}\right)}{\operatorname{std}\left(\{r_k\}_{k=1}^{G}\right)}.
\end{equation}
When all rewards in a group are identical, we set $\widehat{A}_j=0$ for every response in that group.
We update the policy using Group Sequence Policy Optimization (GSPO)~\cite{zheng2025groupsequencepolicyoptimization}, which maximizes the sequence-level objective
\begin{equation}
\label{eq:gspo-objective}
\begin{aligned}
&\mathcal{J}_{\mathrm{GSPO}}(\theta)
= \mathbb{E}_{x\sim P^{(t)},\,
    \{y_j\}_{j=1}^{G} \sim \pi_{\theta_{\text{old}}}(\cdot \mid x)}
\\
&\Biggl[
    \frac{1}{G}\sum_{j=1}^{G}
    \min\Bigl(
        s_j(\theta)\widehat{A}_j,\,
        \operatorname{clip}\bigl(s_j(\theta),1-\epsilon,1+\epsilon\bigr)
        \widehat{A}_j
    \Bigr)
\Biggr],
\end{aligned}
\end{equation}
where $\epsilon>0$ is the clipping parameter and $s_j(\theta)=\left(\frac{\pi_{\theta}(y_j \mid x)}{\pi_{\theta_{\mathrm{old}}}(y_j \mid x)}\right)^{\frac{1}{|y_j|}}$ is the length-normalized sequence likelihood ratio, with $|y_j|$ denoting the number of tokens in response $y_j$.
With the prompt batch size, rollout group size, and number of training steps fixed, our goal is to adapt $P^{(t)}$ online using training feedback to maximize the final policy's overall performance across the $K$ domains.

We conduct single-domain RLVR experiments on MRCL~\cite{luo2026rl}, a multimodal reasoning benchmark spanning five domains: FinMME~\cite{luo2025finmme}, We-Math2.0~\cite{qiao2026we}, MedBookVQA~\cite{yip2025medbookvqa}, Puzzle~\cite{gu2026thinkmorph}, and Navigation~\cite{gu2026thinkmorph}.
The results show that the effects of additional optimization steps and greater prompt diversity vary across domains, motivating adaptive resource allocation.
We therefore propose RLRS (\cref{fig:overview}), which coordinates domain reweighting with prompt resampling.
At training step $t$, the probability of sampling a prompt $x\in\mathcal{D}_i$ is
\begin{equation}
\label{eq:two-stage-sampling}
P_x^{(t)} = p_i^{(t)} q_{x \mid i}^{(t)}\,,
\end{equation}
where $p_i^{(t)}$ is the probability of selecting domain $i$, and $q_{x\mid i}^{(t)}$ is the conditional probability of sampling $x$ within that domain.
At each step, RLRS updates $p_i^{(t)}$ using rollout feedback, adjusting each domain's expected share of the training batch.
It then samples prompts within the selected domains according to $q_{x\mid i}^{(t)}$, favoring those with higher estimated utility.

\subsection{Domain Reweighting}
\label{sec:domain-reweighting}

To motivate adaptive domain allocation, we examine \emph{compute scalability}: the extent to which performance on a domain improves with additional optimization steps while the prompt pool remains fixed.
For each domain $i$, we train using either the full training set $\mathcal{D}^{\text{max}}_i$ or a fixed subset of $n=64$ unique prompts sampled at random.
Both settings use $T=150$ optimization steps and the same batch size.

\begin{figure*}[!ht]
  \centering
  \includegraphics[width=1.0\linewidth]{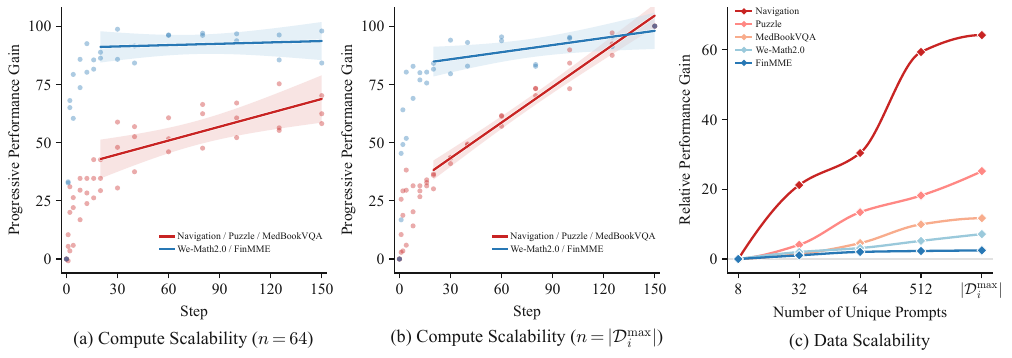}
\caption{
  \textbf{Compute and data scalability in single-domain RLVR across five domains.}
\textbf{(a,b) Compute scalability:} Normalized performance gain using (a) 64 unique prompts and (b) the full prompt pool.
Blue denotes FinMME and We-Math2.0 (lower compute scalability), while red denotes MedBookVQA, Puzzle, and Navigation (higher compute scalability).
Lines show linear fits to observations pooled within each group from step 20 onward; shaded bands indicate 99\% confidence intervals.
\textbf{(c) Data scalability:} Relative performance gain $\Delta_{\text{rel}} M_i(n)$ over the 8-prompt baseline as the number of unique training prompts increases, with the training budget held fixed.
Within the evaluated range, domains with higher compute scalability also benefit more from increased prompt diversity.
}
  \label{fig:single-domain}
\end{figure*}

Let $M_i^{(t)}(n)$ denote test accuracy after $t$ optimization steps using $n$ unique prompts from domain $i$, and let $M_i^{(0)}$ denote accuracy before training.
To compare learning dynamics, we track the normalized performance gain
\begin{equation}
\label{eq:progressive-performance-gain}
\Delta_{\text{prog}} M_i^{(t)}(n) = \frac{M_i^{(t)}(n)-M_i^{(0)}}{M_i^{(T)}(|\mathcal{D}^{\text{max}}_i|)-M_i^{(0)}},
\end{equation}
which expresses the improvement at step $t$ relative to the gain achieved by full-dataset training at step $T$.
As shown in~\cref{fig:single-domain}(a,b), domains exhibit distinct learning dynamics under both training settings.
FinMME and We-Math2.0 achieve a large fraction of their reference gains early in training, followed by saturation and limited improvement from further optimization.
In contrast, MedBookVQA, Puzzle, and Navigation accumulate gains more gradually and continue to improve with additional optimization steps, showing more sustained gains over the evaluated horizon.

These differences in compute scalability highlight the limitations of static sampling under a fixed training budget.
Uniform sampling over the full prompt pool selects domains in proportion to their sizes, potentially favoring saturated head domains over tail domains that continue to benefit from further optimization.
Domain-balanced sampling assigns equal probability to every domain, but does not adapt to differences in their responses to continued training.
These limitations motivate adapting domain allocation to feedback from the evolving policy.

Accordingly, RLRS uses an online curriculum controller to update domain sampling probabilities from rollout feedback.
We instantiate this component with existing curriculum learning algorithms~\cite{chen2025self,wang2025dump,yu2026pac,yang2026transferability}.
Let $\mathcal{H}_t$ denote the history of domain-level rollout feedback through step $t$, and let $\mathcal{C}$ denote the chosen controller.
The domain distribution for the next step is
\begin{equation}
\label{eq:domain-controller}
\mathbf{p}^{(t+1)}=\mathcal{C}(\mathcal{H}_t),
\qquad
\mathbf{p}^{(t)}=\bigl(p_1^{(t)},\ldots,p_K^{(t)}\bigr).
\end{equation}
At step $t$, we sample each prompt in the batch by first drawing a domain $i\sim\operatorname{Categorical}(\mathbf{p}^{(t)})$ and then selecting $x\in\mathcal{D}_i$ with conditional probability $q_{x\mid i}^{(t)}$.
Rollout feedback from this batch is incorporated into $\mathcal{H}_t$ to determine the domain probabilities for step $t+1$.

\subsection{Prompt Resampling}
\label{sec:prompt-resampling}

After domain $i$ is selected with probability $p_i^{(t)}$, RLRS draws prompts from its candidate pool $\mathcal{D}_i$.
To understand the consequences of limited prompt availability in tail domains, we examine \emph{data scalability}: the extent to which performance improves as the number of unique training prompts increases under a fixed optimization budget.
Prior work has shown that RLVR can substantially improve reasoning with very few training examples~\cite{wang2025reinforcementlearningreasoninglarge,shao2025spurious,tan2026scaling,rahman2026can,koksal2025few}.
To assess how this data efficiency varies across domains, we compare single-domain training on the full dataset $\mathcal{D}^{\text{max}}_i$ with training on fixed random subsets of $n\in\{8,32,64,512\}$ unique prompts.
We hold the batch size and total number of optimization steps $T$ fixed, so prompts in smaller pools are reused more frequently on average.
We measure the accuracy improvement over the 8-prompt baseline as
\begin{equation}
\label{eq:relative-performance-gain}
\Delta_{\text{rel}} M_i(n) = M_i^{(T)}(n) - M_i^{(T)}(8).   
\end{equation}
As shown in~\cref{fig:single-domain}(c), the performance gains from increasing the number of unique training prompts vary substantially across domains.
Specifically, FinMME and We-Math2.0 improve only modestly as the prompt pool grows from $8$ to $|\mathcal{D}^{\text{max}}_i|$, indicating lower data scalability over the evaluated range.
In contrast, MedBookVQA, Puzzle, and Navigation benefit substantially from additional unique prompts, with especially pronounced gains for Navigation.
This grouping matches the compute scalability pattern observed in~\cref{fig:single-domain}(a,b).

When domains with higher compute and data scalability lie in the data-scarce tail, allocating them more training opportunities increases reuse of their limited prompt pools.
Uniform sampling within a domain treats all prompts equally, even when their current learning signals differ.
We therefore prioritize prompts with higher estimated utility while retaining uniform sampling for exploration.
Because prompts can be reused at different rates, the amount of rollout evidence supporting these utility estimates may differ substantially across domains.
RLRS uses domain-level reliability to regulate within-domain prioritization, placing greater weight on high-utility prompts as reliability increases.

RLRS adapts $q_{x\mid i}^{(t)}$ by estimating prompt utility from repeated draws and tracking uncertainty in these estimates.
Let $u_x^{(t)}$ denote the expected utility of prompt $x$ under the current rollout policy.
At the beginning of step $t$, we use the Gaussian prior
\begin{equation}
u_x^{(t)} \sim \mathcal{N}(\mu_x^{(t-1)}, v_x^{(t-1)}),
\end{equation}
whose parameters are carried forward from the previous step.
Let $n_x^{(t)}$ denote the number of times prompt $x$ is sampled at step $t$.
When $n_x^{(t)}>0$, we estimate its utility using the mean absolute advantage across its rollout groups:
\begin{equation}
\label{eq:utility}
\hat u^{(t)}_x =
\frac{1}{n^{(t)}_x G}
\sum_{r=1}^{n^{(t)}_x}\sum_{j=1}^{G}
\lvert \widehat A^{(t)}_{r,j}\rvert,
\end{equation}
where $\widehat A_{r,j}^{(t)}$ is the advantage of the $j$-th rollout generated for the $r$-th draw of prompt $x$.
We model each draw's mean absolute advantage as a conditionally independent Gaussian observation with mean $u_x^{(t)}$ and variance $\sigma^2$.
Under this model, $\hat u^{(t)}_x \mid u^{(t)}_x \sim \mathcal{N}(u^{(t)}_x, \sigma^2 / n^{(t)}_x)$.
The posterior mean $\mu_x^{(t)}$ and variance $\tilde v_x^{(t)}$ follow the conjugate updates
\begin{equation}
\label{eq:posterior-update}
\begin{aligned}
\tilde v^{(t)}_x
&=
\left(
\frac{1}{v^{(t-1)}_x}+\frac{n^{(t)}_x}{\sigma^2}
\right)^{-1},\\
\mu^{(t)}_x
&=
\tilde v^{(t)}_x
\left(
\frac{\mu^{(t-1)}_x}{v^{(t-1)}_x}
+
\frac{n^{(t)}_x \hat u^{(t)}_x}{\sigma^2}
\right).
\end{aligned}
\end{equation}
When $n_x^{(t)}=0$, we skip the observation update and set $(\mu_x^{(t)}, \tilde v_x^{(t)})=(\mu_x^{(t-1)}, v_x^{(t-1)})$.

As the policy evolves, changes in the response distribution and rollout advantages can make earlier utility observations stale.
To account for this drift, we add a process variance $\delta^2$ to every prompt's posterior variance at the end of each training step: $v^{(t)}_x = \tilde v^{(t)}_x + \delta^2$. The resulting Gaussian belief
$\mathcal{N}(\mu_x^{(t)},v_x^{(t)})$
serves as the prior for step $t+1$. To quantify how strongly each mean estimate is supported by observed utilities, we maintain a prompt reliability score $r_x^{(t)}\in[0,1]$, initialized as $r_x^{(0)}=0$.
Its update mirrors the posterior mean update in~\cref{eq:posterior-update}:
\begin{equation}
\label{eq:prompt-reliability}
r^{(t)}_x = \tilde v^{(t)}_x \left( \frac{r^{(t-1)}_x}{v^{(t-1)}_x} + \frac{n^{(t)}_x}{\sigma^2} \right).
\end{equation}
Expanding the mean update recursively shows that $r_x^{(t)}$ is the total weight assigned to observed utilities in the posterior mean, while $1-r_x^{(t)}$ is the remaining weight on the initial prior mean $\mu_x^{(0)}$.
This score measures accumulated observational support and remains unchanged without new observations; uncertainty under policy drift is represented separately by the variance.

We define domain-level reliability by averaging prompt reliability over the entire candidate pool:
\begin{equation}
R^{(t)}_i = \frac{1}{|\mathcal{D}_i|}\sum_{x \in \mathcal{D}_i}r^{(t)}_x.
\end{equation}
Prompts that have never been sampled retain zero reliability.
Thus, $R_i^{(t)}$ reflects both sampling coverage and the extent to which observed utilities have reduced the influence of the initial prior means.

During warm-up, RLRS samples uniformly within each selected domain and uses the resulting rollouts to update the utility estimates and reliability scores.
After warm-up, the statistics collected through step $t$ determine the conditional sampling distribution for step $t+1$:
\begin{equation}
\label{eq:prompt-probability}
q^{(t+1)}_{x \mid i}
\propto
\frac{1}{|\mathcal{D}_i|}
+
\frac{\exp(R^{(t)}_i \mu^{(t)}_x / \tau)}
{\sum_{\ell\in\mathcal{D}_i}\exp(R^{(t)}_i \mu^{(t)}_{\ell} / \tau)},
\end{equation}
where $\tau>0$ is the softmax temperature.
When $R_i^{(t)}=0$, the distribution is uniform.
For fixed posterior means, greater reliability strengthens the softmax component's preference for higher-utility prompts, while the uniform component ensures that every prompt retains a conditional sampling probability of at least $1/(2|\mathcal{D}_i|)$ within its domain.
\section{Experiments}
\label{sec:experiment}

\subsection{Datasets}
\label{sec:datasets}

\begin{table}[t]
    \centering
    \caption{Statistics of the multimodal reasoning benchmark.}
    \label{tab:dataset}
    \resizebox{\columnwidth}{!}{%
        \begin{tabular}{lcccc}
            \toprule
            Domain & $|\mathcal{D}_i^{\text{max}}|$ & \# Longtail-1 & \# Longtail-2 & \# Test \\
            \midrule
            FinMME~\cite{luo2025finmme}      & 2,048  & 2,048  & 64   & 1,000   \\
            We-Math2.0~\cite{qiao2026we}  & 2,048  & 861   & 152  & 3,725    \\
            MedBookVQA~\cite{yip2025medbookvqa}  & 1,374  & 362   & 362  & 589    \\
            Puzzle~\cite{gu2026thinkmorph}      & 2,048  & 152   & 861  & 400    \\
            Navigation~\cite{gu2026thinkmorph}  & 1,453  & 64    & 2,048 & 544    \\
            \bottomrule
        \end{tabular}%
    }
\end{table}

\begin{table*}[t]
  \centering
  \caption{
    \textbf{Results on long-tailed multi-domain RLVR.}
    Accuracy (avg@16) is reported as mean $\pm$ standard deviation over three independent runs. \textit{Overall} represents the unweighted mean accuracy across the five domains, computed separately for each run. Shaded rows denote RLRS variants. For each metric within each long-tailed setting, the best mean is in \textbf{bold} and the second-best is \underline{underlined}. Zero-shot reports the model's avg@16 accuracy before training.
  }
  \label{tab:main-results}

  \small
  \setlength{\tabcolsep}{4pt}
  \renewcommand{\arraystretch}{1.13}

  \begin{tabularx}{\textwidth}{
    l@{\hspace{8pt}}*{6}{>{\centering\arraybackslash}X}
  }
    \toprule
      & \textbf{FinMME}
      & \textbf{We-Math2.0}
      & \textbf{MedBookVQA}
      & \textbf{Puzzle}
      & \textbf{Navigation}
      & \textbf{Overall} \\
    \midrule

    Zero-shot
      & 26.75 & 31.25 & 44.88 & 22.36 & 6.91 & 26.43 \\
    \midrule

    \multicolumn{7}{l}{
      \textbf{Longtail-1}\quad
      \textit{Domains with \textbf{higher scalability} in the tail}
    } \\
    \textit{\# Prompts}
      & 2,048 & 861 & 362 & 152 & 64 & -- \\
    \cmidrule(lr){1-7}

    Uniform
      & \maincell{\textbf{47.39}}{0.08} & \maincell{\textbf{56.47}}{0.91} & \maincell{57.07}{1.23}
      & \maincell{37.07}{0.61} & \maincell{24.82}{0.48} & \maincell{44.56}{0.07} \\
    DBS
      & \maincell{45.27}{1.39} & \maincell{55.09}{0.50} & \maincell{58.35}{1.60}
      & \maincell{41.30}{4.17} & \maincell{40.96}{4.77} & \maincell{48.19}{0.56} \\
    PAC
      & \maincell{44.81}{1.32} & \maincell{53.57}{1.49} & \maincell{58.80}{0.68}
      & \maincell{40.72}{0.84} & \maincell{44.05}{7.71} & \maincell{48.39}{2.18} \\
    \rowcolor{black!4}
    RLRS w/ PAC
      & \maincell{\underline{46.63}}{0.85} & \maincell{\underline{56.08}}{1.47} & \maincell{\textbf{61.03}}{0.23}
      & \maincell{\underline{44.08}}{1.11} & \maincell{47.63}{3.88} & \maincell{\underline{51.09}}{1.10} \\
    SEC
      & \maincell{45.96}{1.45} & \maincell{55.14}{0.89} & \maincell{57.86}{0.32}
      & \maincell{37.73}{1.83} & \maincell{\textbf{54.52}}{6.95} & \maincell{50.24}{1.18} \\
    \rowcolor{black!4}
    RLRS w/ SEC
      & \maincell{46.54}{0.07} & \maincell{55.55}{0.83} & \maincell{\underline{59.03}}{0.31}
      & \maincell{\textbf{45.11}}{0.68} & \maincell{\underline{51.14}}{1.37} & \maincell{\textbf{51.47}}{0.23} \\

    \midrule
    \multicolumn{7}{l}{
      \textbf{Longtail-2}\quad
      \textit{Domains with \textbf{lower scalability} in the tail}
    } \\
    \textit{\# Prompts}
      & 64 & 152 & 362 & 861 & 2,048 & -- \\
    \cmidrule(lr){1-7}

    Uniform
      & \maincell{44.50}{2.38} & \maincell{53.12}{1.48} & \maincell{56.89}{0.74}
      & \maincell{\underline{47.30}}{0.31} & \maincell{\textbf{76.10}}{2.23} & \maincell{\underline{55.58}}{0.53} \\
    DBS
      & \maincell{\textbf{46.40}}{0.98} & \maincell{53.65}{0.62} & \maincell{\underline{59.60}}{1.10}
      & \maincell{\textbf{48.55}}{2.62} & \maincell{59.57}{1.32} & \maincell{53.55}{0.53} \\
    PAC
      & \maincell{45.41}{0.46} & \maincell{54.59}{1.12} & \maincell{58.57}{1.48}
      & \maincell{42.16}{1.66} & \maincell{\underline{74.48}}{2.74} & \maincell{55.04}{1.13} \\
    \rowcolor{black!4}
    RLRS w/ PAC
      & \maincell{46.00}{0.71} & \maincell{\underline{55.61}}{1.43} & \maincell{59.36}{1.20}
      & \maincell{45.57}{1.01} & \maincell{73.96}{2.23} & \maincell{\textbf{56.10}}{0.74} \\
    SEC
      & \maincell{\underline{46.37}}{0.48} & \maincell{54.16}{1.25} & \maincell{58.91}{0.43}
      & \maincell{41.12}{1.92} & \maincell{64.28}{6.94} & \maincell{52.97}{1.31} \\
    \rowcolor{black!4}
    RLRS w/ SEC
      & \maincell{46.34}{0.57} & \maincell{\textbf{55.88}}{1.26} & \maincell{\textbf{60.93}}{1.98}
      & \maincell{42.47}{5.13} & \maincell{67.13}{2.26} & \maincell{54.55}{0.17} \\

    \bottomrule
  \end{tabularx}
\end{table*}

To study RLVR on challenging multimodal reasoning tasks, we conduct all experiments on MRCL~\cite{luo2026rl}, a recently released, curated multi-domain benchmark.
MRCL comprises five domains: FinMME~\cite{luo2025finmme} (OCR and financial chart understanding), We-Math2.0~\cite{qiao2026we} (multimodal mathematical reasoning), MedBookVQA~\cite{yip2025medbookvqa} (medical visual understanding in clinical settings), Puzzle~\cite{gu2026thinkmorph} (reasoning about spatial relationships), and Navigation~\cite{gu2026thinkmorph} (map understanding and path planning).
For each domain $i$ with $N_i$ prompts in its original training set, we randomly select a candidate pool $\mathcal{D}^{\text{max}}_i$ of size $|\mathcal{D}^{\text{max}}_i|=\min(N_i,2048)$.

\textbf{Training.} 
We construct two long-tailed training sets, i.e., \textbf{Longtail-1} and \textbf{Longtail-2}, to evaluate RLRS and all baselines. Following~\cite{cui2019class,cao2019learning}, we assign exponentially decaying target sizes to the domains, using the same imbalance ratio in both configurations (\cref{tab:dataset}). The two datasets reverse the domain ordering to serve complementary evaluation purposes. 
Specifically, Longtail-1 places Puzzle and Navigation in the tail and FinMME and We-Math2.0 in the head, testing whether RLRS improves performance when domains with higher observed scalability are data-scarce.
Conversely, Longtail-2 reverses this ordering, providing a complementary robustness check when the more scalable domains lie in the head.
We select prompts at random from each domain's candidate pool.
For Navigation in Longtail-2, we retain all 1,453 unique prompts and add 595 randomly selected copies to obtain 2,048 training entries.

\textbf{Evaluation.} 
We evaluate trained models on the full test sets of all five MRCL domains.
For each test prompt, we generate 16 responses and average their correctness scores.
We average these per-prompt scores across each domain's test set to obtain domain accuracy.
Overall accuracy is the unweighted mean of the five domain accuracies.

\subsection{Baselines}
\label{sec:baselines}
We compare RLRS against four baselines, spanning static sampling strategies and curriculum learning methods. 
\textbf{Uniform} samples all training prompts with equal probability, assigning each domain a sampling probability proportional to its training set size. 
\textbf{DBS} (Domain-Balanced Sampling) assigns an equal sampling probability to each domain. 
\textbf{SEC}~\cite{chen2025self} is a curriculum learning method that estimates domain utility via an exponential moving average of the mean absolute advantages. 
\textbf{PAC}~\cite{yu2026pac} is a curriculum learning method that estimates domain utility by combining mean absolute advantages averaged over a sliding window with reward progress estimated via linear regression. 
DBS, SEC, and PAC all sample prompts uniformly within each selected domain.

\subsection{Implementation Details}
\label{sec:implementation-details}
RLRS can incorporate different curriculum learning algorithms to serve as the domain reweighting controller. For a fair comparison with the corresponding baselines, we separately instantiate RLRS with SEC (RLRS w/ SEC) and PAC (RLRS w/ PAC). All methods perform full-parameter fine-tuning of Qwen3-VL-2B-Instruct~\cite{bai2025qwen3} via GSPO~\cite{zheng2025groupsequencepolicyoptimization}. All training runs for 300 optimization steps with a batch size of 64 prompts, 8 rollouts per prompt, and a learning rate of $10^{-6}$.

For prompt resampling of RLRS, we initialize every prompt with the Gaussian prior $\mathcal{N}(0,1)$, set the observation variance to $\sigma^2 = 1$, and use a process variance of $\delta^2 = 0.02$. The softmax temperature is set to 0.2 and the warm-up period is set to 50 steps. For the SEC controller, we set the exponential moving average smoothing coefficient to 0.5 and the Boltzmann sampling temperature to 0.2. For PAC, we use a sliding window of size 16 and a cold-start period of 50 steps.

\subsection{Experimental Results}
\label{discussions}

\begin{figure*}[t]
  \centering
  \includegraphics[width=1.0\linewidth]{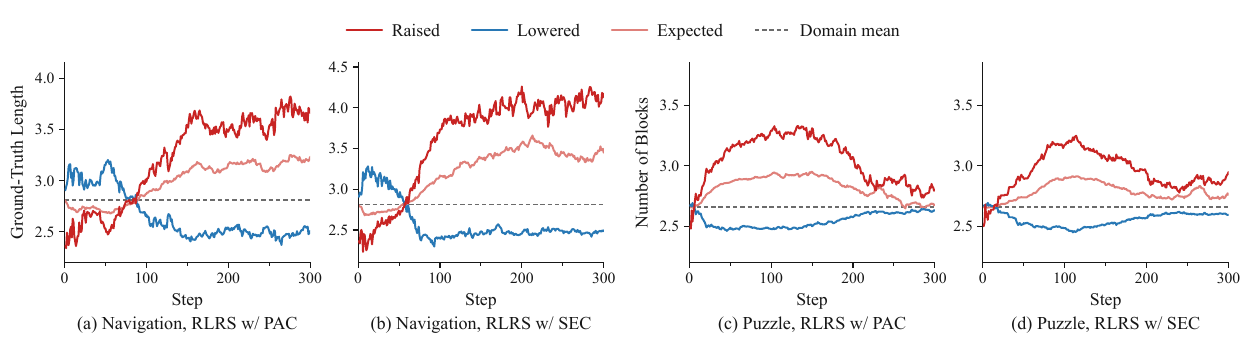}
  \caption{
    \textbf{Domain-adaptive curricula in Puzzle and Navigation on Longtail-1.} 
    Prompt complexity over training steps measured by ground-truth length in Navigation (a,b) and number of blocks in Puzzle (c,d) under RLRS w/ PAC and RLRS w/ SEC. 
    Curves show the mean complexity of prompt groups with sampling probabilities above (\textit{Raised}) or below (\textit{Lowered}) the uniform baseline $1/|\mathcal{D}_i|$, alongside the distribution expectation (\textit{Expected}) and the uniform domain average (\textit{Domain mean}).
  }
  \label{fig:curriculum}
\end{figure*}

\subsubsection{Performance Comparison}
\textbf{Consistency with Single-Domain Scalability.}
\cref{tab:main-results} reports the evaluation results on Longtail-1 and Longtail-2. Comparing the performance of Uniform across the two datasets supports our observations from the single-domain experiments. Under Uniform sampling, prompt diversity and allocated training opportunities are proportional to domain size. For low-scalability domains such as FinMME and We-Math2.0, moving from the head in Longtail-1 to the tail in Longtail-2 substantially reduces the number of unique prompts, yet leads to only minor differences in final accuracy. Conversely, high-scalability domains are sensitive to this distributional shift. When Puzzle and Navigation are placed in the tail in Longtail-1 rather than the head in Longtail-2, their accuracy under Uniform drops from 47.30\% to 37.07\% and from 76.10\% to 24.82\%, respectively. These results confirm that allocating the training budget strictly in proportion to domain size has a limited impact on low-scalability domains, whereas high-scalability domains suffer substantial performance degradation under limited training resources.

\textbf{Longtail-1.}
When high-scalability domains lie in the tail, DBS, PAC, and SEC all outperform Uniform in overall accuracy. Because Uniform samples domains in proportion to their size, it under-allocates training opportunities to Puzzle and Navigation despite their high learning potential. Shifting training resource toward these tail domains improves their accuracy and raises overall performance, demonstrating the necessity of domain reweighting. RLRS further outperforms all baselines in overall accuracy. Specifically, RLRS w/ PAC increases overall accuracy from 48.39\% to 51.09\% compared to PAC, achieving gains across all five domains. RLRS w/ SEC raises overall accuracy from 50.24\% to 51.47\% over SEC. At the domain level, RLRS w/ SEC improves performance on four of the five domains, with accuracy increasing from 57.86\% to 59.03\% on MedBookVQA and from 37.73\% to 45.11\% on Puzzle. These enhancements indicate that in addition to domain reweighting, our prompt resampling mechanism prioritizes prompts with stronger learning signals within each domain to improve training effectiveness under a fixed budget.

\textbf{Longtail-2.}
High-scalability domains (Puzzle and Navigation) are located in the head in Longtail-2, while low-scalability domains (FinMME and We-Math2.0) are placed in the tail. Because domain size already aligns with learning potential, Uniform naturally concentrates the majority of the training budget on the high-scalability head domains, achieving strong overall accuracy. In contrast, DBS, PAC, and SEC underperform Uniform in this setting. These methods divert training budget to the low-scalability tail domains, yielding minimal tail gains due to early saturation while degrading accuracy on the head domains. Incorporating prompt resampling alleviates this trade-off, with RLRS w/ PAC and RLRS w/ SEC improving overall accuracy over PAC and SEC from 55.04\% to 56.10\% and from 52.97\% to 54.55\%, respectively. Compared to Uniform, while RLRS w/ PAC achieves slightly lower accuracy on the two head domains, it improves performance on the remaining three domains through prioritizing high-utility prompts. Consequently, RLRS w/ PAC matches the overall accuracy of Uniform, demonstrating the robustness of our approach across contrasting long-tailed distributions.

\subsubsection{Domain-Adaptive Curricula}
\label{sec:domain-adaptive-curricula}
To examine how prompt resampling evolves during training, we analyze the sampling distributions of Navigation and Puzzle when training with RLRS on Longtail-1. At each training step, we compute the probability of each prompt according to~\cref{eq:prompt-probability}, and identify prompts with probabilities above or below the uniform baseline $1 / |\mathcal{D}_i|$. During warm-up, these probabilities are tracked for analysis while actual prompt sampling remains uniform. In Navigation, the ground-truth of each prompt is a sequence of directional actions, where longer sequences require more steps and indicate greater planning complexity. In Puzzle, prompts contain different numbers of blocks, with more blocks indicating greater spatial complexity. Accordingly, we track the mean ground-truth length in Navigation and the mean block count in Puzzle for both the raised-probability and lowered-probability prompt groups.

As shown in Fig.~\ref{fig:curriculum}(a,b), the sampling distribution in Navigation initially favors simpler prompts with shorter ground-truth lengths. As training progresses, the mean length of the raised-probability group increases and exceeds that of the lowered-probability group, indicating a shift toward more challenging problems. Puzzle exhibits a different trend, as shown in Fig.~\ref{fig:curriculum}(c,d). Early in training, the sampling distribution favors prompts with more blocks, causing the mean block count of the raised-probability group to increase before declining in later stages. The expected block count follows a similar trajectory, moving back toward the domain mean as this preference for more complex puzzles weakens. These domain-specific patterns emerge with both the PAC and SEC controllers. RLRS thus induces distinct domain-adaptive curricula through a shared prompt resampling mechanism driven by evolving utility estimates, without requiring explicit annotations or a predefined ordering of prompts.

\subsection{Ablation Study}

\begin{table}[t]
  \centering
  \caption{
  \textbf{Ablation study of RLRS.}
    We report overall avg@16 accuracy (\%).
  }
  \label{tab:ablation}
  \small
  \setlength{\tabcolsep}{3pt}
  \renewcommand{\arraystretch}{1.0}
  \begin{tabularx}{0.9\columnwidth}{
    @{}l
    *{2}{>{\centering\arraybackslash}X}
    @{}
  }
    \toprule
    \textbf{Method}
      & \textbf{Longtail-1}
      & \textbf{Longtail-2} \\
    \midrule
    RLRS w/ SEC
      & \textbf{51.47}
      & \textbf{54.55} \\
    w/o reliability
      & 50.27       
      & 53.80 \\    
    w/o domain reweighting
      & 49.94       
      & 52.90 \\    
    \bottomrule
  \end{tabularx}
\end{table}

To evaluate the contribution of each component in RLRS, we conduct ablation studies on Longtail-1 and Longtail-2 by comparing ``RLRS w/ SEC'' against two variants. Specifically, ``{RLRS w/o reliability}'' removes domain-level reliability regulation by fixing $R^{(t)}_i = 1$ for all domains throughout training, applying utility prioritization regardless of estimation certainty. ``{RLRS w/o domain reweighting}'' disables the online curriculum controller and fixes the domain sampling probabilities to $p^{(t)}_i = 1/K$ across training steps, while retaining prompt resampling within selected domains.

As shown in~\cref{tab:ablation}, removing reliability reduces overall accuracy by 1.20 and 0.75 percentage on Longtail-1 and Longtail-2, respectively, while removing domain reweighting leads to drops of 1.53 and 1.65 percentage, supporting the effectiveness of both components. On Longtail-2, prompt resampling without domain reweighting even underperforms DBS, highlighting the importance of combining adaptive domain allocation with intra-domain prompt selection.

\section{Related Work}
\label{sec:related-work}

\textbf{Domain Reweighting and Curriculum Learning}
Balancing heterogeneous data distributions has been widely studied through class reweighting in long-tailed recognition~\cite{cui2019class,cao2019learning}, domain mixing in language model pretraining~\cite{xie2023doremi,albalak2023efficient}, and progress-driven task sampling in reinforcement learning~\cite{matiisen2019teacher,jiang2021prioritized}. In multi-domain RLVR, recent online curriculum methods formulate domain allocation as a non-stationary multi-armed bandit problem driven by rollout feedback. SEC~\cite{chen2025self} and DUMP~\cite{wang2025dump} estimate domain learnability from group-relative advantage magnitudes via Boltzmann or UCB schedules, PAC~\cite{yu2026pac} combines advantage magnitudes with reward progress via Thompson Sampling, and TAC~\cite{yang2026transferability} incorporates cross-domain gradient alignment. However, these methods operate only at the coarse domain level and sample prompts uniformly within each domain, whereas our proposed RLRS couples domain reweighting with fine-grained prompt resampling.

\textbf{Prompt Selection in RLVR}
Prioritizing informative instances is a classic reinforcement learning principle exemplified by Prioritized Experience Replay~\cite{schaul2015prioritized}. In group-based RLVR, prompts yielding all-correct or all-incorrect rollouts produce zero advantage and no gradient signal. Post-rollout filtering methods, such as Dynamic Sampling in DAPO~\cite{yu2026dapo} and online difficulty filtering~\cite{bae2026online,cui2025process}, discard zero-variance prompt groups and resample to fill the batch, which incurs substantial extra rollout overhead. Pre-rollout selectors instead prioritize prompts before generation. GRESO~\cite{zheng2026act} skips historically zero-variance prompts based on reward dynamics, while DOTS~\cite{sun2026improving} and Prompt Replay~\cite{baroian2026prompt} target prompts of moderate difficulty via difficulty prediction or online pass-rate buffers. Yet, existing selectors assume single-domain or balanced settings and treat utility estimates across prompts as equally reliable. Under long-tailed distributions, observation frequencies vary sharply between head and tail domains. RLRS addresses this asymmetry by regulating prompt prioritization according to domain-level estimation reliability.
\section{Conclusion}
\label{sec:conclusion}
In this paper, we investigated training resource allocation for multi-domain RLVR under a fixed training budget and long-tailed data distributions. Through controlled single-domain experiments, we demonstrated that multimodal reasoning domains exhibit distinct compute and data scalability, motivating adaptive resource allocation across both domains and individual prompts. To this end, we proposed Reinforcement Learning with Resource-constrained Sampling (RLRS), an approach that coordinates online domain reweighting with reliability-guided prompt resampling. By tracking prompt utility and estimation certainty via conjugate Bayesian updates, RLRS progressively prioritizes informative prompts as domain-level reliability accumulates while maintaining uniform coverage. Extensive experiments across two complementary long-tailed configurations show that RLRS consistently outperforms static sampling and online curriculum baselines in overall accuracy and robustness, while inducing domain-adaptive curricula without predefined difficulty annotations. Regarding limitations, this work focuses on maximizing the utilization of existing prompt pools in data-scarce tail domains rather than expanding their diversity through methods such as data synthesis.

\section{LLM Usage Statement}
The authors take full responsibility for all submitted content, regardless of any LLM or AI-tool use.
ChatGPT was used for language polishing, including editing and refining author-written text.
ChatGPT Work (Codex) was used under the authors' direction to generate implementation code and to assist with editing and refining author-created figures and diagrams.
The authors reviewed, edited, or approved the generated code and retained final control over all AI-assisted content included in the submission.

{
    \small
    \bibliographystyle{ieeenat_fullname}
    \bibliography{main}
}

\clearpage
\setcounter{page}{1}
\maketitlesupplementary
\appendix

\begin{figure*}[!htbp]
  \centering
  \includegraphics[width=1.0\linewidth]{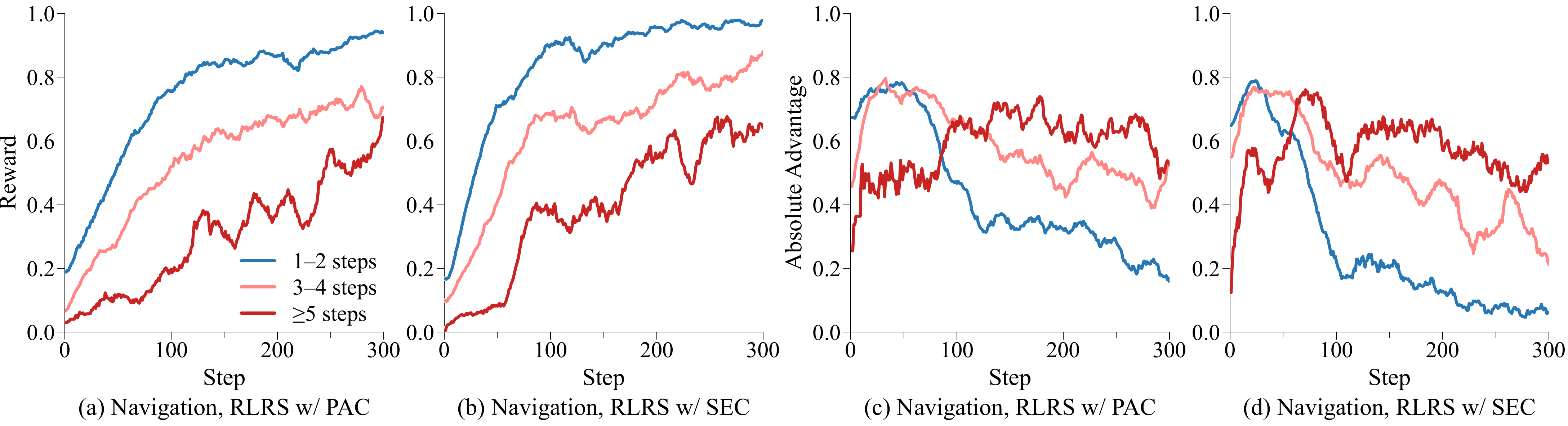}
\caption{
\textbf{Reward and mean absolute advantage across Navigation prompts of different complexities.}
Prompts are grouped by the number of directional actions in their ground-truth sequences (1--2, 3--4, and $\geq$5 steps).
\textbf{(a,b)} Mean rollout reward under RLRS with (a) PAC and (b) SEC as the curriculum controller.
\textbf{(c,d)} Mean absolute advantage under (c) PAC and (d) SEC.}
  \label{fig:navigation_block_lt1}
\end{figure*}

\begin{figure*}[!htbp]
  \centering
  \includegraphics[width=1.0\linewidth]{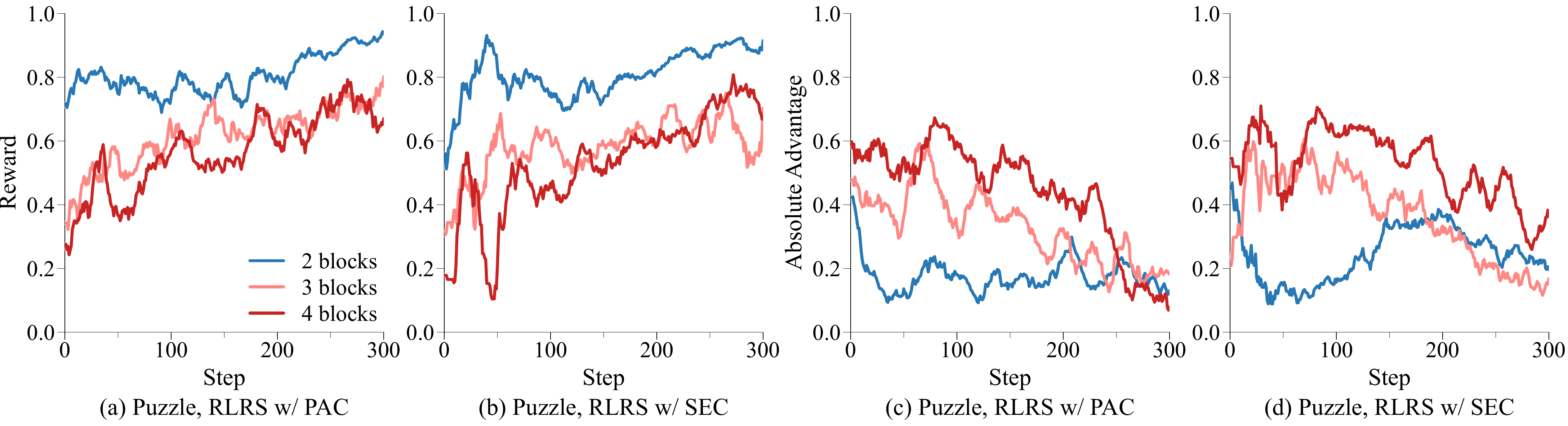}
\caption{
\textbf{Reward and mean absolute advantage across Puzzle prompts of different complexities.}
Prompts are grouped by the number of blocks (2, 3, and 4 blocks).
\textbf{(a,b)} Mean rollout reward under RLRS with (a) PAC and (b) SEC as the curriculum controller.
\textbf{(c,d)} Mean absolute advantage under (c) PAC and (d) SEC.
}
  \label{fig:puzzle_block_lt1}
\end{figure*}

\begin{figure*}[!htbp]
  \centering
  \includegraphics[width=1.0\linewidth]{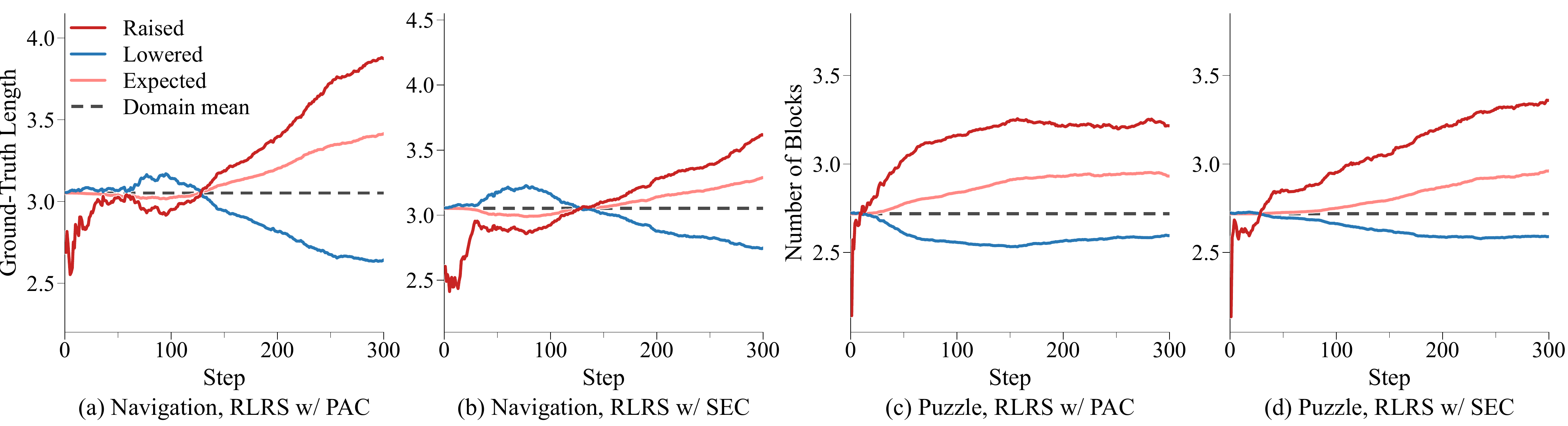}
  \caption{
  \textbf{Domain-adaptive curricula in Puzzle and Navigation on Longtail-2.} 
    Prompt complexity over training steps measured by ground-truth length in Navigation (a,b) and number of blocks in Puzzle (c,d) under RLRS w/ PAC and RLRS w/ SEC. 
    Curves show the mean complexity of prompt groups with sampling probabilities above (\textit{Raised}) or below (\textit{Lowered}) the uniform baseline $1/|\mathcal{D}_i|$, alongside the distribution expectation (\textit{Expected}) and the uniform domain average (\textit{Domain mean}).
  }
  \label{fig:curriculum_lt2}
\end{figure*}

\begin{figure*}[!htbp]
  \centering
  \includegraphics[width=1.0\linewidth]{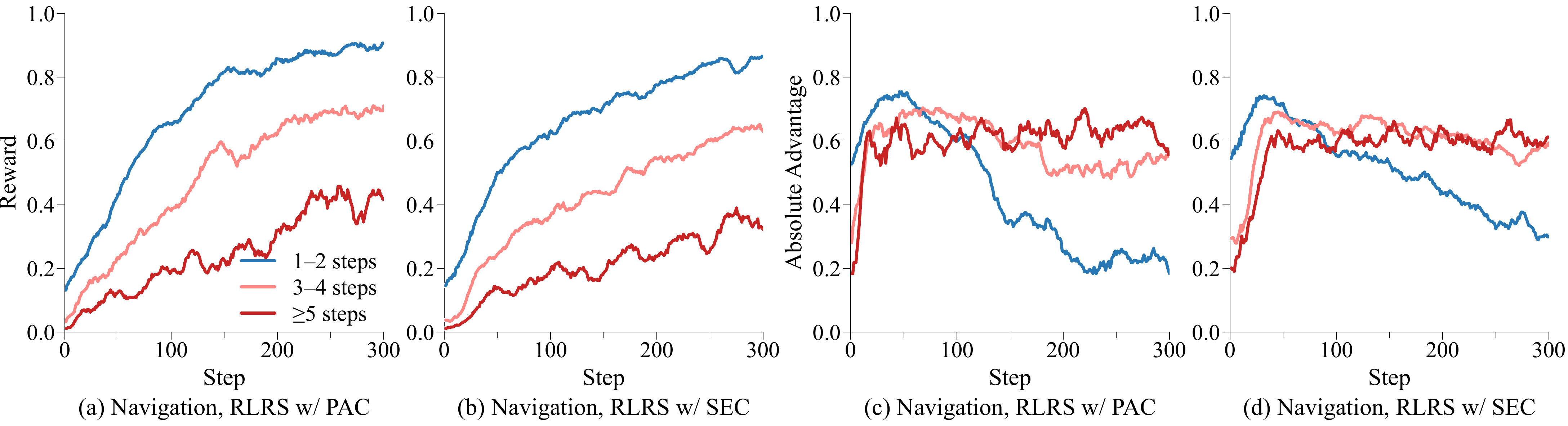}
\caption{
\textbf{Reward and mean absolute advantage across Navigation prompts of different complexities on Longtail-2.}
Prompts are grouped by the number of directional actions in their ground-truth sequences (1--2, 3--4, and $\geq$5 steps).
\textbf{(a,b)} Mean rollout reward under RLRS with (a) PAC and (b) SEC as the curriculum controller.
\textbf{(c,d)} Mean absolute advantage under (c) PAC and (d) SEC.}
  \label{fig:navigation_block_lt2}
\end{figure*}

\begin{figure*}[!htbp]
  \centering
  \includegraphics[width=1.0\linewidth]{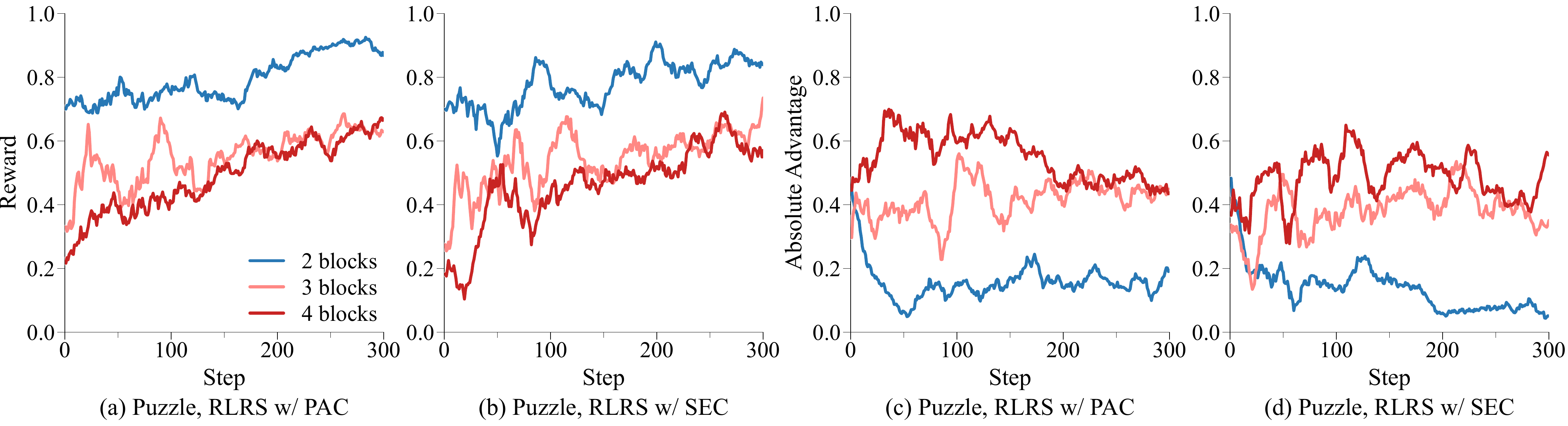}
\caption{
\textbf{Reward and mean absolute advantage across Puzzle prompts of different complexities on Longtail-2.}
Prompts are grouped by the number of blocks (2, 3, and 4 blocks).
\textbf{(a,b)} Mean rollout reward under RLRS with (a) PAC and (b) SEC as the curriculum controller.
\textbf{(c,d)} Mean absolute advantage under (c) PAC and (d) SEC.
}
  \label{fig:puzzle_block_lt2}
\end{figure*}

\section{Analysis of Domain-Adaptive Curricula}
In~\cref{sec:domain-adaptive-curricula}, we show that under the Longtail-1 training setting, RLRS induces domain-adaptive curricula through the prompt resampling mechanism.
Here, we examine these differences in more detail by tracking reward and mean absolute advantage across prompts of different complexities in Navigation and Puzzle.

For Navigation, we group prompts by the number of directional actions in their ground-truth sequences: 1--2, 3--4, and at least 5 steps. Longer sequences indicate greater complexity.
As shown in~\cref{fig:navigation_block_lt1}(a,b), rewards generally increase for all three groups under both RLRS w/ PAC and RLRS w/ SEC.
Prompts requiring 1--2 steps reach high rewards relatively early, with smaller gains later in training.
Their mean absolute advantage also drops sharply and continues to decline, indicating weaker learning signals as training proceeds (\cref{fig:navigation_block_lt1}(c,d)).
Prompts requiring 3--4 steps retain higher mean absolute advantages, although these also decrease over time.
The most complex prompts, requiring at least 5 steps, improve more gradually and maintain the highest mean absolute advantage during much of the later training period.
These harder prompts continue to provide learning signals after simpler prompts become less useful and therefore are increasingly prioritized under the prompt resampling mechanism.

Puzzle shows a different pattern.
We group its prompts by the number of blocks: 2, 3, and 4, where more blocks indicate greater complexity.
As shown in~\cref{fig:puzzle_block_lt1}(a,b), similar to Navigation, rewards generally increase across all three groups, with 2-block prompts maintaining higher rewards.
However, under RLRS w/ PAC, the mean absolute advantages of all three groups decrease to similarly low levels late in training (\cref{fig:puzzle_block_lt1}(c)).
Even the more complex prompts therefore provide relatively weak learning signals at this stage.
RLRS w/ SEC shows a similar overall decline, although 4-block prompts retain higher mean absolute advantages than the other two groups toward the end of training (\cref{fig:puzzle_block_lt1}(d)).
This is because low-complexity prompts are already solved reliably, while many high-complexity prompts yield rollout groups in which all responses are either correct or incorrect.
Both cases provide little within-group reward variation and thus low mean absolute advantage.
As these signals become uniformly weak, RLRS approaches uniform sampling, preserving coverage across prompts.

These results show that prompt complexity alone does not determine learning signal strength.
In Navigation, harder prompts continue to provide stronger signals late in training, whereas in Puzzle, signals weaken across all complexity groups.
By updating prompt utility from rollout feedback, RLRS adapts prompt resampling to these differences.

Under the Longtail-2 setting, Navigation shows a similar pattern to Longtail-1: harder prompts retain stronger learning signals later in training and receive higher sampling probabilities (\cref{fig:curriculum_lt2}(a,b) and \cref{fig:navigation_block_lt2}).
Puzzle, however, behaves differently.
Under both RLRS w/ PAC and RLRS w/ SEC, prompts with 3 or 4 blocks maintain higher mean absolute advantages than those with 2 blocks late in training (\cref{fig:puzzle_block_lt2}(c,d)).
Accordingly, RLRS continues to prioritize more complex Puzzle prompts, with the expected number of blocks remaining above the domain mean (\cref{fig:curriculum_lt2}(c,d)), rather than returning to more uniform coverage as on Longtail-1.
These results further show that the same prompt resampling mechanism adapts to differences in learning signals across training settings.

\begin{figure*}[t]
  \centering
  \includegraphics[width=1.0\linewidth]{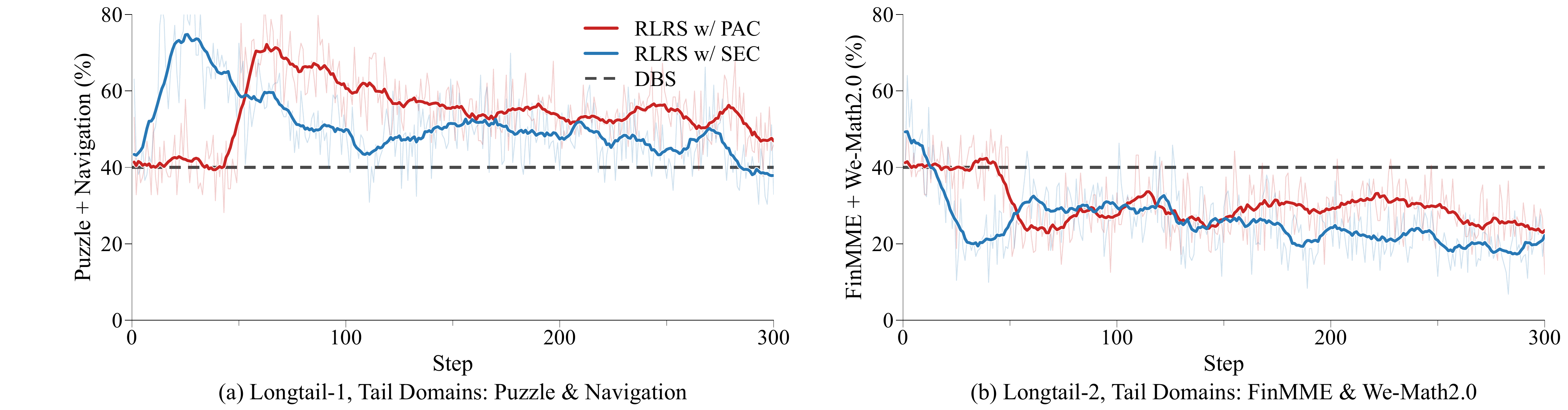}
\caption{
\textbf{Combined sampling probabilities of the tail domains under RLRS w/ PAC and RLRS w/ SEC:}
\textbf{(a)} Puzzle and Navigation on Longtail-1;
\textbf{(b)} FinMME and We-Math2.0 on Longtail-2.
Curves are smoothed using a 15-step window.
The dashed line indicates the fixed combined probability of $40\%$ assigned by DBS.
}
  \label{fig:tail_domain_proportion}
\end{figure*}

\section{Analysis of Domain Reweighting}
\label{sec:analysis-domain-reweighting}

To examine how RLRS adjusts domain allocation, we track the combined sampling probability of the two tail domains under Longtail-1 and Longtail-2.
Domain-Balanced Sampling (DBS) assigns these domains a fixed combined probability of $40\%$.

Under Longtail-1, the tail domains are Puzzle and Navigation, which exhibit higher compute scalability.
As shown in~\cref{fig:tail_domain_proportion}(a), both RLRS variants increase their combined sampling probability early in training, followed by a gradual decline with fluctuations.
The probability remains above DBS baseline throughout the training progress.
This increased allocation is consistent with the sustained gains from additional optimization observed for these domains.

Under Longtail-2, the tail domains are FinMME and We-Math2.0, which exhibit lower compute scalability.
Both variants reduce their combined sampling probability below $40\%$ for most of training (\cref{fig:tail_domain_proportion}(b)).
This pattern is consistent with the early saturation and limited gains from further optimization observed for these domains.
Together, these contrasting trends show that under a fixed training budget, RLRS can both increase and decrease the allocation to tail domains through feedback-driven domain reweighting, in line with their differences in compute scalability.

\section{Details of Multimodal Reasoning Benchmark}
\label{sec:benchmark-details}

This section describes the five domains in the multimodal reasoning benchmark used in our experiments, including their answer formats and the reward functions we adopt following~\cite{luo2026rl}.
We also evaluate the model before RL training to examine its scope for adaptation across domains.

\paragraph{FinMME.}
The FinMME domain~\cite{luo2025finmme} evaluates OCR, financial chart understanding, and numerical reasoning.
It includes single-choice, multiple-answer, and numerical questions.
For single-choice questions, the reward is $1$ if the extracted answer matches the ground truth and $0$ otherwise.
For multiple-answer questions, partially correct answers receive partial rewards.
For numerical questions, the reward is $1$ if the extracted value matches the ground truth within the specified tolerance and $0$ otherwise.

\paragraph{We-Math2.0.}
The We-Math2.0 domain~\cite{qiao2026we} evaluates complex multimodal mathematical reasoning.
Ground-truth answers are represented in LaTeX, and extracted answers are checked for mathematical equivalence.
Questions may require one or multiple answers.
For questions with a single answer, the reward is $1$ if the extracted answer is equivalent to the ground truth and $0$ otherwise.
For questions with multiple answers, the reward is the fraction of correctly answered parts.

\paragraph{MedBookVQA.}
The MedBookVQA domain~\cite{yip2025medbookvqa} evaluates medical visual understanding in challenging clinical scenarios.
Each question has four options and one correct answer.
The reward is $1$ if the extracted answer matches the ground truth and $0$ otherwise.

\paragraph{Puzzle.}
The Puzzle domain~\cite{gu2026thinkmorph} evaluates reasoning about spatial relationships through visual assembly problems.
Each prompt contains $2$, $3$, or $4$ blocks and presents four answer options, with one correct option.
The reward is $1$ if the extracted answer matches the ground truth and $0$ otherwise.

\paragraph{Navigation.}
The Navigation domain~\cite{gu2026thinkmorph} evaluates map understanding and path planning.
Each ground-truth answer is a sequence of directional actions.
We compute the reward based on the longest matching prefix between the extracted sequence and the ground truth.
Let $L$ denote the ground-truth sequence length and $m$ the length of this matching prefix.
The reward is $m/L$, except that a prediction containing the full ground-truth sequence followed by additional actions receives a reward of $0$.
In our experiments, ground-truth lengths range from $1$ to $10$ in the training set and from $2$ to $12$ in the test set.

\paragraph{Scope for adaptation.}
\begin{figure}[t]
  \centering
  \includegraphics[width=0.75\linewidth]{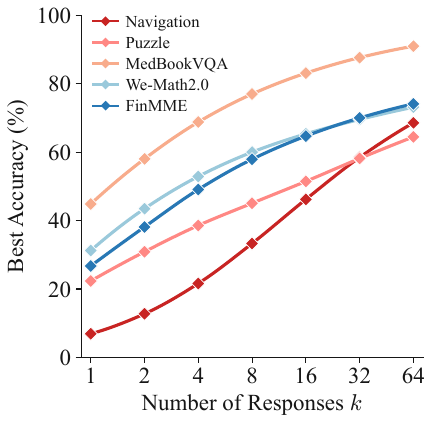}
  \caption{$\operatorname{BestAcc@}k$ of the pre-RLVR model across all five domains as $k$ increases from $1$ to $64$.}
  \label{fig:best_accuracy_at_k}
\end{figure}
Prior work has used $\operatorname{Pass@}k$ at larger values of $k$ to serve as an empirical proxy for the upper bound on the model’s problem-solving performance after RLVR~\cite{yue2025does,dong2026rl}.
Following this approach, we evaluate Qwen3-VL-2B-Instruct before our RLVR training.
Because some domains assign partial credit, we report $\operatorname{BestAcc@}k$, defined as the expected highest score among $k$ independently generated responses, averaged over test prompts. Let $\mathcal{T}_i$ denote the test set of domain $i$. For each prompt $x \in \mathcal{T}_i$, we independently sample $N = 64$ responses and score them using the rules above.
Let $(s_x)_1 \leq \cdots \leq (s_x)_{N}$ denote their scores sorted in ascending order.
For $1 \leq k \leq N$, we compute the unbiased estimator for domain $i$
\begin{equation}
\label{eq:best-accuracy-k}
(\operatorname{BestAcc@}k)_i
=
\frac{1}{|\mathcal{T}_i|}
\sum_{x \in \mathcal{T}_i}
\sum_{j=k}^{N}
\frac{\binom{j-1}{k-1}}{\binom{N}{k}}
(s_x)_j.
\end{equation}
As shown in~\cref{fig:best_accuracy_at_k}, despite substantial differences in compute and data scalability, these domains exhibit high and comparable $\operatorname{BestAcc@}k$ at larger values of $k$.
These results suggest scope for adaptation throughout the benchmark, as higher-reward responses are already accessible before post-training.
They also suggest that the observed differences in compute scalability cannot be explained solely by limited initial capability or low capability ceilings in particular domains.

\section{Theoretical Proofs}
\label{sec:prompt-resampling-proofs}

This section derives the conjugate Bayesian updates used in RLRS and establishes the interpretation of prompt and domain reliability.
It then shows how reliability controls the preference for prompts with higher estimated utility while preserving a lower bound on their sampling probabilities.
We use the notation and observation model in~\cref{sec:prompt-resampling}, with $v_x^{(0)}>0$, $\sigma^2>0$, $\delta^2\geq0$, $\tau>0$, and $r_x^{(0)}=0$.
An empty product is defined as one.

\begin{lemma}[Gaussian update]
\label{lem:gaussian-update}
For a prompt $x$ with $n_x^{(t)}>0$, suppose that
\begin{equation}
\begin{aligned}
u_x^{(t)}
&\sim
\mathcal{N}\!\left(
\mu_x^{(t-1)},v_x^{(t-1)}
\right),\\
\hat u_x^{(t)}\mid u_x^{(t)}
&\sim
\mathcal{N}\!\left(
u_x^{(t)},\frac{\sigma^2}{n_x^{(t)}}
\right).
\end{aligned}
\end{equation}
The posterior distribution is
$\mathcal{N}(\mu_x^{(t)},\tilde v_x^{(t)})$, where
\begin{equation}
\begin{aligned}
\tilde v_x^{(t)}
&=
\left(
\frac{1}{v_x^{(t-1)}}
+\frac{n_x^{(t)}}{\sigma^2}
\right)^{-1},\\
\mu_x^{(t)}
&=
\tilde v_x^{(t)}
\left(
\frac{\mu_x^{(t-1)}}{v_x^{(t-1)}}
+\frac{n_x^{(t)}\hat u_x^{(t)}}{\sigma^2}
\right).
\end{aligned}
\end{equation}
\end{lemma}

\begin{proof}
By Bayes' rule,
\begin{equation}
\begin{aligned}
&p\!\left(u_x^{(t)}\mid\hat u_x^{(t)}\right)\\
&\quad\propto
\exp\!\left[
-\frac{(u_x^{(t)}-\mu_x^{(t-1)})^2}
{2v_x^{(t-1)}}
-\frac{n_x^{(t)}(u_x^{(t)}-\hat u_x^{(t)})^2}
{2\sigma^2}
\right].
\end{aligned}
\end{equation}
Matching the quadratic and linear coefficients in $u_x^{(t)}$ gives
\begin{equation}
\begin{aligned}
\frac{1}{\tilde v_x^{(t)}}
&=
\frac{1}{v_x^{(t-1)}}
+\frac{n_x^{(t)}}{\sigma^2},\\
\frac{\mu_x^{(t)}}{\tilde v_x^{(t)}}
&=
\frac{\mu_x^{(t-1)}}{v_x^{(t-1)}}
+\frac{n_x^{(t)}\hat u_x^{(t)}}{\sigma^2}.
\end{aligned}
\end{equation}
Completing the square therefore yields
\begin{equation}
p\!\left(u_x^{(t)}\mid\hat u_x^{(t)}\right)
\propto
\exp\!\left[
-\frac{(u_x^{(t)}-\mu_x^{(t)})^2}
{2\tilde v_x^{(t)}}
\right].
\end{equation}
Thus, the posterior is Gaussian with the stated mean and variance.
\end{proof}

For the following analysis, define
\begin{equation}
\label{eq:app-update-gain}
\kappa_x^{(t)}
=
\frac{n_x^{(t)}v_x^{(t-1)}}
{\sigma^2+n_x^{(t)}v_x^{(t-1)}}.
\end{equation}
When $n_x^{(t)}>0$, the updates in~\cref{lem:gaussian-update} can equivalently be written as
\begin{equation}
\label{eq:app-weighted-update}
\begin{aligned}
\tilde v_x^{(t)}
&=
(1-\kappa_x^{(t)})v_x^{(t-1)},\\
\mu_x^{(t)}
&=
(1-\kappa_x^{(t)})\mu_x^{(t-1)}
+\kappa_x^{(t)}\hat u_x^{(t)}.
\end{aligned}
\end{equation}
When $n_x^{(t)}=0$, no observation is available and the prior is retained.
In this case, $\kappa_x^{(t)}=0$ and
$(\mu_x^{(t)},\tilde v_x^{(t)})
=(\mu_x^{(t-1)},v_x^{(t-1)})$.
After the observation update, RLRS sets
$v_x^{(t)}=\tilde v_x^{(t)}+\delta^2$
as the prior variance for step $t+1$, while retaining
$\mu_x^{(t)}$ as the prior mean.

\begin{proposition}[Observation weights and prompt reliability]
\label{prop:prompt-reliability}
For each prompt $x$, the reliability update in~\cref{eq:prompt-reliability} satisfies
\begin{equation}
\label{eq:app-reliability-product}
r_x^{(t)}
=
1-\prod_{s=1}^{t}(1-\kappa_x^{(s)}).
\end{equation}
The posterior mean admits the expansion
\begin{equation}
\label{eq:app-mean-expansion}
\begin{aligned}
\mu_x^{(t)}
={}&
(1-r_x^{(t)})\mu_x^{(0)}\\
&+
\sum_{\substack{1\leq s\leq t\\n_x^{(s)}>0}}
\kappa_x^{(s)}
\left[
\prod_{h=s+1}^{t}(1-\kappa_x^{(h)})
\right]
\hat u_x^{(s)}.
\end{aligned}
\end{equation}
The coefficients of the observed utilities are nonnegative and sum to $r_x^{(t)}$.
Moreover,
\begin{equation}
0\leq r_x^{(t-1)}\leq r_x^{(t)}\leq1,
\end{equation}
and $r_x^{(t)}=r_x^{(t-1)}$ whenever $n_x^{(t)}=0$.
\end{proposition}

\begin{proof}
Using~\cref{eq:app-update-gain}, the reliability update becomes
\begin{equation}
\label{eq:app-reliability-recursion}
r_x^{(t)}
=
(1-\kappa_x^{(t)})r_x^{(t-1)}
+\kappa_x^{(t)}.
\end{equation}
Hence,
\begin{equation}
1-r_x^{(t)}
=
(1-\kappa_x^{(t)})(1-r_x^{(t-1)}).
\end{equation}
Applying this identity recursively and using $r_x^{(0)}=0$ yields~\cref{eq:app-reliability-product}.

Similarly, recursively expanding the mean update in~\cref{eq:app-weighted-update}, with the mean unchanged at steps without observations, gives
\begin{equation}
\begin{aligned}
\mu_x^{(t)}
={}&
\left[
\prod_{s=1}^{t}(1-\kappa_x^{(s)})
\right]\mu_x^{(0)}\\
&+
\sum_{\substack{1\leq s\leq t\\n_x^{(s)}>0}}
\kappa_x^{(s)}
\left[
\prod_{h=s+1}^{t}(1-\kappa_x^{(h)})
\right]
\hat u_x^{(s)}.
\end{aligned}
\end{equation}
Substituting~\cref{eq:app-reliability-product} gives~\cref{eq:app-mean-expansion}.
The observation coefficients sum to
\begin{equation}
\begin{aligned}
&\sum_{s=1}^{t}
\kappa_x^{(s)}
\prod_{h=s+1}^{t}(1-\kappa_x^{(h)})\\
&\qquad=
1-\prod_{s=1}^{t}(1-\kappa_x^{(s)})
=
r_x^{(t)},
\end{aligned}
\end{equation}
where steps without observations contribute zero because $\kappa_x^{(s)}=0$.

Since $0\leq\kappa_x^{(t)}<1$, the coefficients are nonnegative and~\cref{eq:app-reliability-product} implies $r_x^{(t)}\in[0,1]$.
Finally,~\cref{eq:app-reliability-recursion} gives
\begin{equation}
r_x^{(t)}-r_x^{(t-1)}
=
\kappa_x^{(t)}(1-r_x^{(t-1)})
\geq0.
\end{equation}
When $n_x^{(t)}=0$, the right-hand side is zero.
\end{proof}

\begin{corollary}[Coverage and domain reliability]
\label{cor:domain-reliability}
Let
\begin{equation}
\mathcal O_i^{(t)}
=
\left\{
x\in\mathcal D_i:
\sum_{s=1}^{t}n_x^{(s)}>0
\right\}
\end{equation}
denote the prompts observed in domain $i$ through step $t$.
If $\mathcal O_i^{(t)}\neq\varnothing$, then
\begin{equation}
\label{eq:app-domain-reliability}
R_i^{(t)}
=
\frac{|\mathcal O_i^{(t)}|}{|\mathcal D_i|}
\left(
\frac{1}{|\mathcal O_i^{(t)}|}
\sum_{x\in\mathcal O_i^{(t)}}r_x^{(t)}
\right).
\end{equation}
If $\mathcal O_i^{(t)}=\varnothing$, then $R_i^{(t)}=0$.
In either case,
\begin{equation}
0\leq R_i^{(t)}
\leq
\frac{|\mathcal O_i^{(t)}|}{|\mathcal D_i|}.
\end{equation}
\end{corollary}

\begin{proof}
By~\cref{prop:prompt-reliability}, a prompt that has never been observed has zero reliability.
Therefore,
\begin{equation}
R_i^{(t)}
=
\frac{1}{|\mathcal D_i|}
\sum_{x\in\mathcal O_i^{(t)}}r_x^{(t)}.
\end{equation}
When $\mathcal O_i^{(t)}\neq\varnothing$, multiplying and dividing by $|\mathcal O_i^{(t)}|$ gives~\cref{eq:app-domain-reliability}.
The bounds follow from $r_x^{(t)}\in[0,1]$.
When $\mathcal O_i^{(t)}=\varnothing$, the sum is zero.
\end{proof}

Thus, domain reliability equals the fraction of prompts observed multiplied by their average reliability.
Repeated observations of a small subset cannot raise domain reliability above the fraction of the candidate pool that has been observed.

\begin{proposition}[Reliability and prompt sampling]
\label{prop:reliability-sampling}
Fix a domain $i$ and its posterior means
$\{\mu_x^{(t)}:x\in\mathcal D_i\}$.
For $R\in[0,1]$, define
\begin{equation}
s_{x\mid i}^{(t)}(R)
=
\frac{\exp(R\mu_x^{(t)}/\tau)}
{\sum_{\ell\in\mathcal D_i}\exp(R\mu_\ell^{(t)}/\tau)}
\end{equation}
and
\begin{equation}
\label{eq:app-normalized-sampling}
q_{x\mid i}^{(t+1)}(R)
=
\frac{1}{2|\mathcal D_i|}
+\frac12 s_{x\mid i}^{(t)}(R).
\end{equation}
Setting $R=R_i^{(t)}$ recovers the sampling distribution in~\cref{eq:prompt-probability}.
For every $x\in\mathcal D_i$,
\begin{equation}
q_{x\mid i}^{(t+1)}(0)
=
\frac{1}{|\mathcal D_i|},
\qquad
q_{x\mid i}^{(t+1)}(R)
\geq
\frac{1}{2|\mathcal D_i|}.
\end{equation}
Furthermore, the expected posterior mean under this distribution,
\begin{equation}
\sum_{x\in\mathcal D_i}
q_{x\mid i}^{(t+1)}(R)\mu_x^{(t)},
\end{equation}
is nondecreasing in $R$, and is strictly increasing if the posterior means are not all equal.
\end{proposition}

\begin{proof}
The uniform term and the softmax term in~\cref{eq:prompt-probability} each sum to one over $\mathcal D_i$.
Their sum therefore has normalization constant two, giving~\cref{eq:app-normalized-sampling}.
At $R=0$, the softmax distribution is uniform, so
$q_{x\mid i}^{(t+1)}(0)=1/|\mathcal D_i|$.
The probability lower bound follows from
$s_{x\mid i}^{(t)}(R)\geq0$.

For fixed posterior means, differentiating the softmax probabilities gives
\begin{equation}
\begin{aligned}
\frac{\mathrm d}{\mathrm dR}s_{x\mid i}^{(t)}(R)
=
\frac{s_{x\mid i}^{(t)}(R)}{\tau}
\Biggl(
\mu_x^{(t)}
-
\sum_{\ell\in\mathcal D_i}
s_{\ell\mid i}^{(t)}(R)\mu_\ell^{(t)}
\Biggr).
\end{aligned}
\end{equation}
Consequently,
\begin{equation}
\begin{aligned}
&\frac{\mathrm d}{\mathrm dR}
\sum_{x\in\mathcal D_i}
q_{x\mid i}^{(t+1)}(R)\mu_x^{(t)}\\
&\qquad=
\frac{1}{2\tau}
\operatorname{Var}_{x\sim s_{\cdot\mid i}^{(t)}(R)}
\!\left(\mu_x^{(t)}\right)
\geq0,
\end{aligned}
\end{equation}
where the variance is strictly positive whenever the posterior means are not all equal.
\end{proof}

\paragraph{Interpretation.}
Prompt reliability measures the total weight of observed utilities in the posterior mean.
Uncertainty under policy drift is represented separately by the variance.
Without new observations, reliability remains unchanged while the variance increases by $\delta^2$ at each step.
In the sampling distribution, the uniform and softmax components retain equal mixture weights. Increasing domain reliability strengthens the softmax component's preference for higher posterior means, as established in~\cref{prop:reliability-sampling}.

\section{Implementation Details}
\label{sec:implementation-details-appendix}

We implement RLRS and all baseline methods in the \texttt{verl}~\cite{sheng2024hybridflow} framework.
All methods perform full-parameter fine-tuning of Qwen3-VL-2B-Instruct~\cite{bai2025qwen3} using GSPO~\cite{zheng2025groupsequencepolicyoptimization}.
We use AdamW~\cite{loshchilov2019decoupledweightdecayregularization} with a constant learning rate of $10^{-6}$, a weight decay of $0.01$, and no learning-rate warm-up.
Each training run consists of 300 optimization steps with a batch size of 64 prompts and 8 rollouts per prompt.
The optimization mini-batch size equals the training batch size, which yields one gradient update per rollout batch. For rollout generation, we use a sampling temperature of $1.0$ and a maximum response length of 2,048 tokens.
No KL penalty is applied to the policy. 
During inference, we use temperature 0.7, top-$p$ 0.8, and top-$k$ 20. The max generation length is set to 2,048 tokens across all five domains.
We use the same hyperparameter settings for each curriculum learning algorithm when it serves as the curriculum controller in RLRS and when it is run as a standalone baseline.
For SEC, we set the learning rate of the exponential moving average to $0.5$ and the Boltzmann sampling temperature to $0.2$.
For PAC, we use a sliding window of 16 steps and a cold-start phase of 50 steps.
We conduct all the experiments on NVIDIA A800 GPUs. The prompt templates adopted for both training and inference are shown in~\cref{fig:prompt_template}.

\begin{figure*}[t]
\label{fig:prompt_template}
\begin{cotpromptbox}

\textbf{MedBookVQA:}\\
``You are an AI assistant helping to solve the following problem based on the image(s).\\
Instructions:\\
Please think step-by-step and put the final answer in \promptboxed.\\
Rules for the final answer in \promptboxed:\\
- Multiple Choice: Output the uppercase option letter ONLY (e.g., A, B, C, D, E...).\\
\{question\}''

\promptgap

\textbf{Navigation:}\\
``You are an AI assistant helping to solve the following problem based on the image(s).\\
Instructions:\\
Please think step-by-step and put the final answer in \promptboxed.\\
Hints:\\
You need to first determine the size of the grid, then determine the coordinates of the hole, player, and gift, and finally perform path planning.\\
Note: There is one and only one shortest path.\\
Rules for the final answer in \promptboxed:\\
- Only provide your solution as a sequence of capital letter which should be comma-separated.\\
\{question\}''

\promptgap

\textbf{We-Math2:}\\
``You are an AI assistant helping to solve the following problem based on the image(s).\\
Instructions:\\
Please think step-by-step and put the final answer in \promptboxed.\\
Rules for the final answer in \promptboxed:\\
- Multiple Choice: Output the uppercase option letter ONLY (e.g., A, B, C, D, E...).\\
- Yes/No: Output Yes or No ONLY.\\
- Numerical: Output the number ONLY.\\
- Fill-in-the-blank: Output the answer phrase or word directly.\\
- Math Formula: Output the LaTeX expression enclosed in single dollar signs (e.g., \texttt{\$x=y\$}).\\
\{question\}''

\promptgap

\textbf{Puzzle:}\\
``You are an AI assistant helping to solve the following problem based on the image(s).\\
Instructions:\\
Please think step-by-step and put the final answer in \promptboxed.\\
Rules for the final answer in \promptboxed:\\
- Multiple Choice: Output the uppercase option letter ONLY (e.g., A, B, C, D, E...).\\
\{question\}''

\promptgap

\textbf{FinMME:}\\
``You are an AI assistant helping to solve the following problem based on the image(s).\\
Instructions:\\
Please think step-by-step and put the final answer in \promptboxed.\\
Rules for the final answer in \promptboxed:\\
- Multiple Choice: If one or more options are correct, output the uppercase option letter(s) ONLY. If there are multiple answers, separate them with commas (e.g., A,C,D).\\
- Numerical: Output the number ONLY.\\
\{question\}''

\end{cotpromptbox}
\end{figure*}

\end{document}